\PassOptionsToClass{12pt}{jmlr}
\documentclass{colt2026}
\jmlrproceedings{}{}\jmlrvolume{}\jmlryear{2026}\jmlrworkshop{Preprint, arXiv:2612.25536, version 2, December 16, 2026}
\usepackage[T1]{fontenc}
\usepackage{times}
\usepackage{mathtools,booktabs,enumitem}
\title[Stable Compression at Finite Littlestone Dimension]{Stable Sample Compression and Recursive Teaching\\ at Finite Littlestone Dimension}

\coltauthor{\Name{Jianghong Zhou} \Email{\normalfont\small zhoujianghong232@gmail.com}\\
 \Name{Hao Rong}\\
 \Name{Chen Lin}}
\hypersetup{pdfauthor={Jianghong Zhou, Hao Rong, Chen Lin},pdftitle={Stable Sample Compression and Recursive Teaching at Finite Littlestone Dimension}}
\newcommand{\cH}{\mathcal H}
\newcommand{\cQ}{\mathcal Q}
\newcommand{\cF}{\mathcal F}
\newcommand{\VC}{\operatorname{VC}}
\newcommand{\LD}{\operatorname{Ldim}}
\newcommand{\RT}{\operatorname{RTD}}
\newcommand{\TD}{\operatorname{TD}}
\newcommand{\err}{\operatorname{err}}
\newcommand{\E}{\mathbb E}
\newcommand{\ent}{\mathsf H}
\newcommand{\restr}[2]{#1\vert_{#2}}
\newcommand{\eps}{\varepsilon}
\begin{document}
\maketitle

\begin{abstract}
When can stable sample compression or recursive teaching require quadratically many examples in the VC dimension $d$?
For finite Littlestone dimension $\ell$ we obtain a common upper bound of $O(d\log^2(2+\ell/d))$ for $d\ge1$. It is linear for $\ell=O(d)$ and $O(d\log^2(2+d))$ for polynomial $\ell$. Since $\ell\le\log|\cH|$, this contains the bound $O(d\log^2(2+\log|\cH|/d))$ for finite classes of \citet{huanglu} and extends it to infinite classes.
The message is an unordered labeled subset with no side information. Deleting unselected points preserves the subset itself.
For finite classes the teaching bound holds on every projection. A quadratic lower bound for either task requires $\ell/d\ge2^{\Omega(\sqrt d)}$ and hence a domain of size at least $2^{2^{\Omega(\sqrt d)}}$.
The proof combines their random half-sample with a potential defined by query trees that may stop early, whose initial deficit is controlled by counting approximate paths. A deterministic argument based on merging summaries gives the exponent three.
We also give a finite class with a proper stable scheme of size two for which taking the first available message in any fixed order requires size three. The additive gap grows without bound under products.
\end{abstract}

\section{Introduction}

Consider a family of partially labeled samples. We wish to choose a few labeled points that occur together in some sample and ensure that any two samples containing all the chosen points agree wherever both give a label. If every sample labels the same set of coordinates, the chosen points identify a single labeling. If the domains vary, the samples containing these points can be different, yet one predictor can still fit all of them.

The distinction matters for stability. Suppose we can make such a choice in \emph{every} nonempty subfamily. Remove all samples containing the selected points, and repeat. An encoder can then use the first selection contained in its input. Deleting points outside this selection can never reveal an earlier one. This gives stable compression, while the same operation on fully labeled samples gives a recursive teaching order.

Our main result bounds the number of points needed in this operation in terms of two dimensions. The VC dimension controls simultaneous approximation of empirical errors. The Littlestone dimension controls how long an adversary can sustain a sequence of conflicts.

\subsection{Results and context}
Let $\varnothing\ne\cH\subseteq\{0,1\}^X$. We identify a partial function with its graph. A sample $s$ is \emph{realizable} if $s\subseteq h$ for some $h\in\cH$. We allow infinite partial functions unless explicitly stated otherwise. A compression scheme consists of two fixed maps. The encoder selects a finite subset $\kappa(s)\subseteq s$, and the decoder returns a function $\rho(\kappa(s))\in\{0,1\}^X$ extending $s$. The size of the scheme is the supremum of $|\kappa(s)|$. The decoder can be improper, meaning its output may lie outside $\cH$. We require
\begin{equation}\label{eq:stability}
 \kappa(s)\subseteq u\subseteq s\quad\Longrightarrow\quad \kappa(u)=\kappa(s).
\end{equation}
In particular $\rho(\kappa(u))=\rho(\kappa(s))$ under the same condition, which gives stability of the reconstructed predictor \citep{stable,hk}. The decoder receives only the selected labeled set. Repeated copies of an example can be dropped before encoding. Write $\mathrm{sc}(\cH)$ for the minimum size subject to \eqref{eq:stability}, or $+\infty$ if no finite bound is possible.

The VC dimension $d$ is the largest size of a set on which $\cH$ realizes all binary labelings. A binary query tree of depth $T$ assigns a coordinate $x_i(y_{<i})$ to every prefix of $i-1$ answers, for $1\le i\le T$. A path $y\in\{0,1\}^T$ is realized by $h$ if $h(x_i(y_{<i}))=y_i$ at every step. The Littlestone dimension $\ell$ is the largest depth of a tree on which every path is realized \citep{littlestone}. Either dimension can be infinite. A fixed list of shattered coordinates gives $d\le\ell$. We use base-two logarithms and write $\ln$ for natural logarithms.

\begin{theorem}[Stable compression and teaching]\label{thm:main}
Suppose $\ell<\infty$. There is a scheme satisfying both subset stability \eqref{eq:stability} and prediction stability $\rho(\kappa(u))=\rho(\kappa(s))$ whenever $\kappa(s)\subseteq u\subseteq s$. Its size is at most
\begin{equation}\label{eq:bound}
 K(d,\ell)=
 \begin{cases}
 d,&d\le 1,\\
 \min\big\{\ell,\ C d\log^2(2+\ell/d)\big\},&d\ge 2,
 \end{cases}
\end{equation}
where $C$ is absolute. If $\cH$ is finite, every restriction of $\cH$ to a subset of $X$ has recursive teaching dimension at most $K(d,\ell)$.
\end{theorem}

For a finite class, the recursive teaching dimension measures the largest number of labeled points needed to identify the next concept when an easiest remaining concept is removed at every step \citep{zilles,doliwa}. We give the exact definition in Section~\ref{sec:peel}. The next consequence makes the scale of the bound explicit.

\begin{corollary}[Necessary size for quadratic behavior]\label{cor:scale}
On a domain of size $n$ and for $d\ge 2$, both bounds in Theorem~\ref{thm:main} are at most
\[
 C d\log^2(2+\log(en/d)) .
\]
For $n=2^d$ we have $\ell\le d^2$ and the bound is $O(d\log^2(2+d))$. The same order holds whenever $n\le\exp(d^{O(1)})$. Along any sequence with $d\to\infty$, if either the minimum stable compression size or the recursive teaching dimension is $\Omega(d^2)$, then
\[
 \ell/d\ \ge\ 2^{\Omega(\sqrt d)}
 \qquad\text{and}\qquad n/d\ \ge\ 2^{2^{\Omega(\sqrt d)}} .
\]
\end{corollary}

Indeed, different realized paths require different hypotheses, so $2^\ell\le|\cH|\le(en/d)^d$, where the second inequality is proved in Lemma~\ref{lem:trace}. Substitution gives the first claim. For $n=2^d$, use $e/d\le1$ for $d\ge3$ and $|\cH|\le B(4,2)=11$ for $d=2$. A lower bound $c d^2$ implies $\log(2+\ell/d)\ge(c d/C)^{1/2}$. Exponentiate once, then use $\ell/d\le\log(en/d)$ and exponentiate again. Since our scheme satisfies both stability conditions, the same conclusion follows from a lower bound for prediction stability alone. For compression we use only $\mathrm{sc}(\cH)\le p(\cH)$, where $p$ is the list cost defined below. Equality can fail.

\paragraph{Related work.}
For finite classes write $M=|\cH|$, $U=\log(2+\log M)$ and $V=\log(2+\ell/d)$ for $d\ge1$. Since $\ell\le\log M$, we have $V\le U$. Table~\ref{tab:rtd} compares bounds for recursive teaching, including their different dependence on class size.
\begin{table}[t]
\centering\footnotesize
\begin{tabular}{@{}ll@{}}\toprule
Source & Upper bound on $\RT(\cH)$\\\midrule
\citet{mswy} & $O(d\,2^d U)$\\
\citet{cct} & $d\,2^{d+1}$\\
\citet{hu} & $O(d^2)$\\
\citet{huanglu} & $O(dU^2)$\\
Theorem~\ref{thm:main} & $O(\min\{\ell,dV^2\})$\\
\bottomrule
\end{tabular}
\caption{Upper bounds on the recursive teaching dimension of a finite class, with $M=|\cH|$,
$U=\log(2+\log M)$ and $V=\log(2+\ell/d)\le U$.}\label{tab:rtd}
\end{table}

The double logarithm in \citet{mswy} enters with an exponential factor in $d$. We pay one more power of the logarithm but can use $\ell$ and a linear prefactor. The dimension-only bound of \citet{hu} is preferable for large $V$. The $\Omega(\log\log M)$ lower bound of \citet{cpz} concerns a greedy rule that chooses two labeled points to minimize the remaining class. Our encoder uses a fixed list whose order is determined globally.

\citet{chen} and \citet{benevides} report quadratic teaching lower bounds. The latter paper also announces a quadratic lower bound for stable compression despite optimal ordinary unlabeled compression of size $d$. Their proof uses no-clash teaching \citep{ksz}, where no two concepts may both agree with each other's assigned examples. Indeed, if two distinct full rows contained each other's messages, stability on the union of the messages would force the same prediction on both rows. Ordinary compression \citep{fw,cai} does not impose this condition. An earlier preprint on teaching and compression was withdrawn \citep{withdrawn}. \citet{hannekeshaeiri} independently construct classes with quadratic recursive teaching, no-clash teaching and stable compression together with ordinary compression of size $O(d)$.

\paragraph{Relation to Huang and Lu.}
The first version of this paper (arXiv:2612.25536v1, 15 December 2026) proved Theorem~\ref{thm:main} with exponent three, and $3-2/(d+1)$ by discrepancy, using the merge argument of Sections~\ref{sec:trees} and~\ref{sec:disc}. One day later \citet{huanglu} bounded the same list cost for finite classes by $O(d\log^2(2+\log|\cH|/d))$ using a weighted log partition function on a random half-sample. They also construct classes with a stable scheme of size $d$ on which every fixed order needs $\Omega(d^2)$ points, which is far stronger than the additive gap of Section~\ref{sec:example}. Section~\ref{sec:square} adapts their potential to the Littlestone dimension. Their objective, their concave charge and the two optimality comparisons are used unchanged. What is new is the potential: an infimum over query trees with early stopping replaces their log partition function, and the Littlestone dimension enters through the count of approximate paths. Section~\ref{sec:experts} gives a second proof that keeps the partition function. Since $\ell\le\log|\cH|$, the resulting bound implies theirs.

\paragraph{Sizes of the lower-bound constructions.}
Both domains exceed the threshold in Corollary~\ref{cor:scale}. With fields of near-minimal size, the construction of \citet{chen} has $n=2^{2^{\Theta(d^2)}}$. The construction underlying \citet{benevides} iterates an exponential-size lift $\Theta(d^2)$ times \citep{lean}. Section~\ref{app:scale} derives the recurrences and bounds on $\ell$. The lower bounds motivate the question and are used only for comparison. Our upper bounds are self-contained.

\paragraph{The cost of fixing an order.}
Section~\ref{sec:example} gives classes with proper stable schemes of size $2k$ on which every fixed ordering of the messages requires size at least $3k$ when the encoder takes the first contained message. Thus even for finite classes, a lower bound for this list representation need not hold for general stable schemes.

\paragraph{Proof idea.}
A family in which every small selection leaves a conflict lets us ask another question with both answers possible. Keeping all the answers gives the elementary bound $\ell$. To continue much longer, we periodically discard half the points in two equal-sized summaries. The merge-and-reduce method from deterministic sampling \citep{cm,bagchi} normally approximates a given data stream. Here the stored points determine which question can be asked next. At all times the stored points must occur together in some sample from the original family. At the end, a hypothesis fitting the stored points has small error on the entire path. Yet for $\ell\ge1$, at depth $16\ell$ some path forces every hypothesis to have error greater than $1/8$. We prove both the counting bound and the dimension-dependent approximation estimate below. This argument yields the exponent three.

For the exponent two we replace the summaries by a single weighted key. A potential rewards a key when a random half of its weighted points already makes every hypothesis costly, and charges a concave price for weight. At an optimal key, deleting a point or raising its weight cannot help, and comparing the two shows that the error at each light point is correlated with an independent sign. The VC dimension limits the total correlation. In \citet{huanglu} the potential is a log partition function over a finite class under the uniform prior, and its initial deficit is $\ln|\cH|$. We use instead the least expected cost of continuing with any query tree under fair answers, where each step is credited $3/8$. Counting approximate paths bounds its deficit by $512\ell$, and its concavity is all that the comparisons need.

\section{A selection rule for arbitrary sample domains}\label{sec:peel}

For any nonempty family $\cQ$ of realizable samples and finite labeled set $t$, let
$\cQ_t=\{s\in\cQ:t\subseteq s\}$. Call $t$ a \emph{present key} when $\cQ_t\ne\varnothing$. It is \emph{successful} if it is present and the members of $\cQ_t$ agree on pairwise intersections of their domains. Equivalently, their union is a partial function. Put
\[
 p_{\cQ}=\min\{|t|:t\text{ is successful in }\cQ\},
 \qquad p(\cH)=\sup_{\cQ}p_{\cQ},
\]
with empty minimum $+\infty$. The supremum includes families that are not closed under taking subsets. This freedom is essential because deletion of samples changes the family.

\begin{proposition}[Selection in order]\label{prop:peel}
If $p(\cH)<\infty$, a scheme of size at most $p(\cH)$ satisfies \eqref{eq:stability}. Moreover, $p(\cH)$ is the least size among schemes that scan a fixed well-ordered list of keys and use the first one contained in the sample.
\end{proposition}
\begin{proof}
Start with all realizable samples. In the current nonempty family choose a successful key of size at most $p(\cH)$ and remove every sample containing it. For this key set the decoder equal to the union of the removed samples, completed by zero elsewhere. No key can be chosen twice. For unused messages define the decoder arbitrarily.

For arbitrary sets we use the usual axiom of choice. Well-order the candidate keys to make each choice definite, and take the intersection of the remaining families at each limit ordinal. If the process continued through an ordinal of cardinality larger than the set of keys, it would choose more distinct keys than exist. Thus it exhausts the samples. List the keys in the order in which they were actually chosen. Each sample is removed at the first listed key it contains, so this encoder and decoder are consistent. Every intermediate sample $u$ in \eqref{eq:stability} still contains that key. An earlier key in $u$ would already have been in $s$.

Conversely, given such a list and a nonempty family, take the earliest key present anywhere in the family. Every member containing it uses it, and the common reconstruction extends them all. This key is successful and has size bounded by the scheme size.
\end{proof}

The construction is an existence proof and carries no efficiency or measurability guarantee.

For a finite nonempty class $J$ and $h\in J$, define
\[
 \TD(h,J)=\min\{|D|:D\subseteq X,\ 
       \{g\in J:\restr{g}{D}=\restr{h}{D}\}=\{h\}\}.
\]
For finite $\cH$ define
\[
 \RT(\cH)=\max_{\varnothing\ne J\subseteq\cH}\min_{h\in J}\TD(h,J),
 \qquad
 \RT^*(\cH)=\max_{D\subseteq X}\RT(\restr{\cH}{D}),
\]
where a projection keeps each distinct trace once. The first formula agrees with recursive removal of an easiest row. It bounds the cost at each removal, and for any $J$ the first removed member of $J$ has a teaching set that still works inside $J$. This proves the reverse bound as well.

\begin{proposition}\label{prop:teach}
For finite $\cH$, restricting the supremum defining $p(\cH)$ to families whose samples all have the same domain gives exactly $\RT^*(\cH)$. In particular,
\[
 d\le\RT^*(\cH)\le p(\cH).
\]
\end{proposition}
\begin{proof}
On a common domain $D$, compatible samples are identical. A successful key therefore singles out a word in a nonempty subfamily of $\restr{\cH}{D}$, and every isolating set gives such a key by attaching the word's labels. Maximizing over the subfamily and $D$ proves the equality. On a shattered $d$-set all $2^d$ words occur, and no word is isolated by fewer than $d$ entries.
\end{proof}

\subsection{The elementary bound and the endpoints}\label{sec:elementary}
The shattered-set argument gives $p(\cH)\ge d$ even for infinite $\cH$. If $p_{\cQ}\ge k$, then every present key of size less than $k$ has two extensions in $\cQ$ disagreeing at some new coordinate. Query that coordinate and append the answer to the key. Either answer preserves presence. Starting with the empty key gives a completely realized tree of depth $k$, so $p(\cH)\le\ell$. If $d=0$, the empty key always works.

For $d=1$ and finite $\ell$, consider a family with a conflict. Among coordinates at which both labels occur in the family, take an inclusion-minimal halfspace
$A=\{h\in\cH:h(x)=a\}$, allowing both choices of $a$.
Such a halfspace exists. Otherwise there are arbitrarily long strictly nested chains of nonempty proper halfspaces. A chain of $2^r-1$ such sets partitions $\cH$ into $2^r$ nonempty pieces, counting the $2^r-2$ internal gaps, the innermost set and the outside of the largest. Querying membership in the middle set and recursing on each half realizes depth $r$, contrary to finite $\ell$.
If the key $\{(x,a)\}$ fails, both labels at some $y$ occur inside $A$. Both must also occur outside $A$, since a missing label there would yield a strictly smaller eligible halfspace. Then $x,y$ are shattered. This contradiction proves $p(\cH)=1$.

\section{From persistent conflicts to long query trees}\label{sec:trees}

For a nonempty list $S=((x_i,y_i))_{i=1}^n$, write
$\err_S(h)=n^{-1}\sum_i \mathbf{1}\{h(x_i)\ne y_i\}$. Lists here record positions in an analysis of a path. The actual compression message remains an unordered set. Suppose that for some $m\ge1$ and $\eps\ge0$, every list $S$ of $2m$ labeled points admits a sublist $S'$ of exactly $m$ positions with
\begin{equation}\label{eq:half}
 \sup_{h\in\cH}|\err_{S'}(h)-\err_S(h)|\le\eps.
\end{equation}
Lemma~\ref{lem:random} below gives $\eps=C_0\sqrt{d/m}$ for $d\ge1$.

\begin{lemma}[Extending the tree]\label{lem:extend}
Let $L\ge 1$ be an integer. If \eqref{eq:half} holds and $p_{\cQ}\ge m(L+1)$, there is a tree of depth $T=m2^L$ with the following property. Each path has $m$ positions with distinct coordinates forming a present key of size $m$. Every hypothesis agreeing with that key makes at most $L\eps T$ mistakes on the path.
\end{lemma}
\begin{proof}
At each node store a current block of fewer than $m$ answers and a sequence of summaries. Each summary holds $m$ labeled points. A level-$j$ summary represents $2^j$ successive blocks. Initially everything is empty. Repeat the following operations.
\begin{enumerate}
\item Take $t$ to be the union of the stored points. Choose a coordinate of disagreement for two members of $\cQ_t$. Ask this question and add the answer to the current block.
\item When the current block fills, close it as a level-zero summary and start an empty block. Whenever the two newest summaries have the same level $j$, apply \eqref{eq:half} to their concatenation and replace them by the selected level-$(j+1)$ summary. Continue until the levels are distinct.
\end{enumerate}
We check that all choices exist. After $b$ completed blocks the levels are exactly the positions of the ones in the binary expansion of $b$, in decreasing order. This follows by induction because each replacement is a binary carry. Immediately before any question, $b<2^L$. Thus at most $Lm+(m-1)$ points are present. The initial key is present in $\cQ$. Whenever the current key is present, its size forces a conflict by hypothesis. The queried coordinate lies outside its domain, and either answer gives a present enlarged key. The replacements only delete points, so the stored union stays present. Consequently, all coordinates stored across the current block and all summaries are pairwise distinct at every step. A discarded coordinate may be queried again. Fixing every choice from the history so far defines a single tree for all paths.

For each $h$ a level-$j$ summary approximates the error rate on the represented segment to within $j\eps$. This is exact at level zero. At a merge both represented segments have equal length, and both summaries have equal size. Averaging the child errors costs at most $j\eps$, and the new selection costs at most $\eps$ more. This induction holds for every $h$ simultaneously, including a hypothesis chosen after seeing the entire path.

At the end, exactly one level-$L$ summary remains. Its key occurs in some realizable sample, so at least one hypothesis fits it. Every such hypothesis has zero summary error, hence error at most $L\eps$ on the path.
\end{proof}

\subsection{Counting paths in an adaptive tree}
Write $B(T,r)=\sum_{j=0}^{\min\{T,\lfloor r\rfloor\}}\binom Tj$ for $r\ge0$, and put $B(T,-1)=0$. For $0\le u\le1/2$, let $H_2(u)=-u\log u-(1-u)\log(1-u)$, with $0\log0=0$. We use
\begin{equation}\label{eq:hball}
 B(T,uT)\le 2^{T H_2(u)}.
\end{equation}
For $0<u\le1/2$ draw $T$ independent bits with probability $u$ of a one. Each word of weight $k\le uT$ has probability $u^k(1-u)^{T-k}\ge 2^{-T H_2(u)}$. Sum these probabilities and use the trivial bound of one. The case $u=0$ is immediate.

\begin{lemma}[Approximate paths]\label{lem:path}
In any fixed depth-$T$ binary query tree, the number of paths on which some $h\in\cH$ makes at most $r$ mistakes is at most $B(T,r)B(T,\ell)$.
\end{lemma}
\begin{proof}
First count exactly realized paths. Along any such path keep the subclass consistent with the answers so far. Predict the label whose subclass has larger Littlestone dimension, breaking ties deterministically and assigning dimension $-1$ to the empty class. If the current dimension is $a$, both children cannot have dimension $a$, since attaching their depth-$a$ trees at the current query would realize depth $a+1$. Thus a mistake strictly decreases the dimension. There are at most $\ell$ mistakes, and their positions determine the whole path by replaying the predictions. This proves the exact path bound $B(T,\ell)$, a tree version of the trace bound \citep{littlestone,bdps,bhaskar}.

For each mask $e\in\{0,1\}^T$ of weight at most $r$, form a new tree whose query at prefix $z_{<i}$ is $x_i(z_{<i}\oplus e_{<i})$, where $\oplus$ denotes bitwise addition modulo two. If $h$ disagrees with the answers on path $y$ exactly at the positions of $e$, then $z=y\oplus e$ is realized by $h$ in the new tree. This map is injective for fixed $e$. Summing the exact bound over masks proves the claim. Changing the tree is essential because a flipped answer can change every later query.
\end{proof}

\begin{proposition}[Transfer from balanced selection]\label{prop:transfer}
If \eqref{eq:half} holds, $L\eps\le 1/8$ and $m2^L\ge16\ell$, then $p(\cH)<m(L+1)$.
\end{proposition}
\begin{proof}
Otherwise some family has $p_{\cQ}\ge m(L+1)$ since key sizes are integral. Lemma~\ref{lem:extend} produces a tree in which all paths admit error rate at most $1/8$. Lemma~\ref{lem:path} and \eqref{eq:hball} give
\[
 2^T\le B(T,T/8)B(T,\ell)
 \le 2^{T[H_2(1/8)+H_2(1/16)]}<2^T.
\]
For the last inequality, substituting the two fractions and clearing logarithms reduces the claim to $2^{96}<7^{14}15^{15}$.
\end{proof}

\subsection{Traces and packing}\label{app:pack}
We give the counting and packing arguments \citep{sauer,haussler} used in the next subsection and in Corollary~\ref{cor:scale}.
\begin{lemma}[Traces and edges]\label{lem:trace}
Let $\cF\subseteq\{0,1\}^N$ have VC dimension at most $d$. Then $|\cF|\le B(N,d)$, and at most $d|\cF|$ unordered pairs differ at exactly one position. For $1\le d\le N$,
$B(N,d)\le(eN/d)^d$.
\end{lemma}
\begin{proof}
The first two claims hold for the empty family, for $N=0$, and for $d=0$. Otherwise delete the last coordinate from the two slices to obtain families $V_0,V_1$. Their union $U$ has dimension at most $d$, and their intersection $I$ has dimension at most $d-1$ since any set shattered by $I$ gains the last coordinate in $\cF$. Now $|\cF|=|U|+|I|$. Induction on $N$ and Pascal's identity give the trace bound.

Write $a(V)$ for the number of pairs at distance one in $V$. A pair counted in both slices belongs to both $U$ and $I$, and every pair counted once belongs to $U$. The last coordinate contributes $|I|$ more edges. Induction gives
\[
 a(\cF)\le a(U)+a(I)+|I|\le d|U|+(d-1)|I|+|I|=d|\cF|.
\]
Finally $(d/N)^d B(N,d)\le (1+d/N)^N\le e^d$ by the binomial expansion.
\end{proof}

\begin{lemma}[Packing]\label{lem:pack}
If $N,d\ge1$ and distinct rows of $\cF$ as above differ in at least $\delta N$ positions, $0<\delta\le1$, then $|\cF|\le2(4e/\delta)^d$.
\end{lemma}
\begin{proof}
Write $M=|\cF|$. With positive integer weights on vertices, weight each distance-one edge by the smaller endpoint weight. Summing Lemma~\ref{lem:trace} on the subfamilies of weight at least $k$, over all positive integers $k$, bounds total edge weight by $d$ times total vertex weight.

Sample $s=\lceil4d/\delta\rceil$ positions independently and uniformly with replacement. Weight each distinct projected row by its number of preimages. By symmetry the expected edge weight in the last direction is at most $dM/s$. Condition on the first $s-1$ positions. A group of $r$ rows with identical projections there splits into groups of sizes $r_0,r_1$ according to the last bit. Its expected contribution is at least
\[
 \E\min(r_0,r_1)\ \ge\ \E(r_0 r_1)/r
 \ \ge\ \delta\binom r2/r=\delta(r-1)/2 ,
\]
since each unordered pair splits with probability at least $\delta$. If $Z$ is the number of groups, we get $\delta(M-\E Z)/2\le dM/s$, so $\E Z\ge M/2$. On the other hand $d\le s-1<4d/\delta$, and Lemma~\ref{lem:trace} bounds $Z$ by $(4e/\delta)^d$.
\end{proof}

\subsection{Random halving and the main bound}\label{sec:derive}

On a list of $N=2m$ points let $\cF$ consist of the error rows $f(h)=(\mathbf{1}\{h(x_i)\ne y_i\})_{i=1}^N$. There are finitely many distinct rows. Two entries from the same coordinate are identical or complementary on every row, and flipping fixed labels preserves shattering. Hence $\VC(\cF)\le d$ even with repetitions.

\begin{lemma}[Random halving]\label{lem:random}
For $d\ge1$, pair the positions arbitrarily and keep one uniformly random member of each pair independently. The expected supremum in \eqref{eq:half} is at most $C_0\sqrt{d/m}$ for an absolute $C_0\ge1$.
\end{lemma}
\begin{proof}
Number each pair consecutively and use independent uniform signs $\xi_i$ to specify the choices. The difference of means for row $f$ equals $Z(f)/N$, where
\[
 Z(v)=\sum_{i=1}^m \xi_i(v_{2i-1}-v_{2i}).
\]
For real $a$, independence and $\cosh u\le e^{u^2/2}$ by power series give $\E e^{aZ(v)}\le e^{a^2\|v\|_2^2}$. For $b$ vectors of norm at most $R$, summing over both signs and using convexity gives
$e^{a\E\max_v|Z(v)|}\le2b\,e^{a^2R^2}$ for $a>0$. Taking $a=\sqrt{\ln(2b)}/R$ bounds the expected maximum by $2R\sqrt{\ln(2b)}$ for $R>0$.

At scale $i=0,1,\ldots$ take a maximal set $P_i$ of rows at pairwise Hamming distance greater than $N2^{-i}$. Stop when $N2^{-i}<1$. The first set has one row, and the last contains all rows. Each row of $P_i$ for $i>0$ has a parent in $P_{i-1}$ at distance at most $N2^{1-i}$. Record each child minus its parent, and at level zero record the root. Include the all-ones row at level zero as well for use in Section~\ref{sec:disc}. By the packing bound in Lemma~\ref{lem:pack} above there are at most $(A2^i)^d$ vectors per level for $A=8e$. Their norms are at most $\sqrt{2N2^{-i}}$. Each row telescopes along its parent chain. Summing the expected maxima over levels gives
\[
 \E\max_{f\in\cF}|Z(f)|\le C_1\sqrt{Nd}
 \sum_{i\ge0}2^{-i/2}\sqrt{i+1}\le C_2\sqrt{Nd}.
\]
The sum converges by comparison with $\sum_{i\ge0}(i+1)2^{-i/2}$. Divide by $N$.
\end{proof}

\noindent\textbf{A first bound with exponent three.}
For $d\ge2$ set
\[
 L=\lceil\log(16\ell/d)\rceil,\qquad m=\lceil64 C_0^2 d L^2\rceil .
\]
Some choice in Lemma~\ref{lem:random} has error at most $\eps=C_0\sqrt{d/m}$. Fix such a choice for each list. The resulting scheme uses no random bits. Since $L\eps\le1/8$ and $m2^L\ge16\ell$, Proposition~\ref{prop:transfer} gives $p(\cH)<m(L+1)\le C d\log^3(2+\ell/d)$. Section~\ref{sec:square} improves the exponent to two by a different argument and completes the proof of Theorem~\ref{thm:main}.

\paragraph{Refinement for fixed dimension.}
Section~\ref{sec:disc} replaces random halving by partial coloring and yields
\begin{equation}\label{eq:fine}
 p(\cH)\le C d^{d/(d+1)}[\log(2+\ell/d)]^{3-2/(d+1)}\qquad(d\ge2).
\end{equation}
The prefactor is $\Theta(d)$ since $1\le d^{1/(d+1)}\le2$. The gain is in the logarithmic exponent, for example $7/3$ at $d=2$. Theorem~\ref{thm:square} supersedes both estimates for $p(\cH)$. We keep the merge argument because its summaries are deterministic and explicit, and because it gives Proposition~\ref{prop:prior}.

\section{The sharper logarithmic exponent}\label{sec:disc}

We track the constants in a multiscale partial coloring argument \citep{matousek}. We make no priority claim for the discrepancy estimate. What matters here is that its constant is uniform in the dimension.
\begin{lemma}[Balanced selection]\label{lem:balanced}
For $d\ge2$ and $\VC(\cH)\le d$, condition \eqref{eq:half} holds with $\eps=C_3\sqrt d\,m^{-(d+1)/(2d)}$ for an absolute $C_3\ge1$.
\end{lemma}
To obtain \eqref{eq:fine}, retain $L=\lceil\log(16\ell/d)\rceil$ but use
$m=\lceil(8C_3\sqrt d\,L)^{2d/(d+1)}\rceil$.
Then $L\eps\le1/8$ and $m\ge d$ since $d^{1/d}\le2$. Proposition~\ref{prop:transfer} gives $p(\cH)<m(L+1)$, with $1+2d/(d+1)=3-2/(d+1)$ as claimed. We now prove the lemma.
\subsection{The cost of recording a signed sum}
For probabilities $p_j$ of a finite-valued variable $Z$ and any distribution $q$ positive on their support, the entropy in bits satisfies
\[
 \ent(Z)=\sum_{p_j>0}p_j\log(1/p_j)\le\sum_{p_j>0}p_j\log(1/q_j).
\]
Indeed, summing $p_j\ln(q_j/p_j)\le q_j-p_j$ over the support gives a nonpositive sum. Comparing a joint law to the product of its marginals gives subadditivity of entropy.

\begin{lemma}\label{lem:entropy}
Let $\xi$ have independent uniform signs and let $v\in\mathbb R^N$ be nonzero.
Round $\langle\xi,v\rangle/\Delta$ to the nearest integer $Z$, with a fixed tie rule.
For $t=\Delta/\|v\|_2>0$ and absolute constants $c,C_4>0$,
\[
 \ent(Z)\le
 \begin{cases}
 C_4\log(2/t),&0<t\le1,\\
 C_4\exp(-ct^2),&t\ge1 .
 \end{cases}
\]
\end{lemma}
\begin{proof}
Independence and $\cosh u\le e^{u^2/2}$, by comparing power series, give
$\E e^{a\langle\xi,v\rangle}\le e^{a^2\|v\|_2^2/2}$. On the event $\langle\xi,v\rangle\ge b>0$ the exponential is at least $e^{ab}$ for $a>0$. Taking $a=b/\|v\|_2^2$ and including the other tail gives
\[
 \Pr(|Z|\ge k)\le2\exp(-(k-1/2)^2t^2/2),\qquad k\ge1 .
\]
Sum over $k$ to bound $\E|Z|$. For $t\le1$, comparison with the integral of $2e^{-x^2t^2/8}$ over $x\ge0$ gives $O(1/t)$. For $t\ge1$, the first term is $2e^{-t^2/8}$ and successive ratios are at most $e^{-t^2}$. Comparison with the probability mass proportional to $e^{-\lambda|j|}$ on the integers now yields
\[
 \ent(Z)\ln2\le\lambda\E|Z|+\ln\frac{1+e^{-\lambda}}{1-e^{-\lambda}} .
\]
Take $\lambda=t$ in the first range, using $1-e^{-t}\ge t/2$. In the second take $\lambda=t^2/16$. Both terms are then $O(e^{-t^2/16})$.
\end{proof}

\subsection{Partial coloring and exact balance}

Put $\beta=(d-1)/(2d)$, so $1/4\le\beta<1/2$. We first color more than $N/4$ positions with signs, leaving zero on the others. We claim that the resulting vector $\chi$ can be chosen so that
\begin{equation}\label{eq:partial}
 |\langle\chi,f\rangle|\le C_6\sqrt d\,N^\beta
 \qquad(f\in\cF\cup\{\mathbf{1}\}),
\end{equation}
where $\mathbf{1}$ is the all-ones row. Here $N\ge1$ may be odd. Assume $\cF$ is nonempty.

Use the levels, parent differences and two initial records from the proof of Lemma~\ref{lem:random} with this $N$. Their construction does not require pairing. At level $i$ there are at most $(A2^i)^d$ vectors of norm at most $\sqrt{2N2^{-i}}$, where $A=8e$.

Let $i_*=\log(N^{1/d}/A)$, write $j=i-i_*$, and use rounding width
\[
 \Delta_i=D\sqrt{Ad}\,N^\beta\,2^{-|j|/4}.
\]
Here $D\ge2$ will be absolute. For one random sign vector $\xi$, round the signed sums of all nonzero recorded vectors as in Lemma~\ref{lem:entropy}. At level $i$ there are at most $N2^{dj}$ records and each satisfies
\[
 \Delta_i/\|v\|_2\ge (D/\sqrt2)\sqrt d\,2^{j/2-|j|/4}.
\]

We show that the joint entropy is at most $N/10$. By subadditivity, after division by $N$ the contribution from a level with $j\ge0$ is at most
\[
 C_4\,2^{dj}\exp(-cD^2 d\,2^{j/2}/2).
\]
Choose $D$ large enough that $j\ln 2\le cD^2 2^{j/2}/4$ for all $j\ge0$, possible since $j2^{-j/2}$ is bounded. Put $b=cD^2/2$. Using $d\ge2$, $2^{j/2}\ge1+j(\ln 2)/2$ and unit spacing, the sum over $j\ge0$ is at most
\[
 C_4\sum_{r=0}^\infty e^{-b(1+r(\ln 2)/2)}
 = C_4 e^{-b}/(1-2^{-b/2}).
\]
This also covers $i_*<0$, when there are no negative $j$. For $j<0$ use $t\ge D2^{-3|j|/4}$ in Lemma~\ref{lem:entropy}. Each normalized contribution is at most $C_7(1+|j|)4^{-|j|}$. For any integer $J\ge1$ the tail with $|j|\ge J$ is at most
$C_7\sum_{r\ge J}(2+r)4^{-r}\le 3C_7(J+2)4^{-J}$.
On $-J<j<0$ the sum is at most $J C_4\exp(-cD^2 2^{-3J/2})$ once $D\ge 2^{3J/4}$. Choose $J$ to make the tail less than $1/30$, then increase $D$ to make each other bound less than $1/30$. These choices work for every $N,d$ and every fractional part of $i_*$.

The most probable joint value has probability at least $2^{-N/10}$, since entropy is at least the negative logarithm of the largest atom. At least $2^{9N/10}$ sign vectors therefore give the same rounded values. By \eqref{eq:hball} a ball of radius $\lfloor N/4\rfloor$ contains at most $2^{NH_2(1/4)}<2^{9N/10}$ vectors. Choose two in the same fiber at distance greater than $N/4$ and take half their difference as $\chi$. On each recorded vector its absolute signed sum is at most $\Delta_i/2$. Following parents to the root expresses each row as a telescoping sum. Since $\sum_i2^{-|i-i_*|/4}$ is bounded by an absolute constant, this proves \eqref{eq:partial}, including the all-ones row.

\noindent\textbf{Proof of Lemma~\ref{lem:balanced}.}
Repeat \eqref{eq:partial} on the remaining positions until all are colored. Projection cannot increase VC dimension. Here $d\ge2$ gives $\beta\ge1/4$, ensuring geometric decay uniformly in $d$. When $d=1$ we would have $\beta=0$, so this summation would fail. Section~\ref{sec:elementary} handles that case directly. After $k$ steps there are at most $(3/4)^kN$ uncolored positions, so the full coloring has discrepancy at most
\[
 C_6\sqrt d\,N^\beta\sum_{k\ge0}(3/4)^{k/4}
 = C_8\sqrt d\,N^\beta
\]
on every row and on $\mathbf{1}$. For $N=2m$, the absolute difference $b$ of the two color counts is even and bounded by this same quantity. Flip $b/2$ majority signs. This balances the colors and increases any binary row's absolute discrepancy by at most $b$. Keep the $m$ positive positions. For the final signs $\chi$, the difference between the retained mean and the full mean of $f$ is $\langle\chi,f\rangle/N$. Apply this to the error rows and use $\beta-1=-(d+1)/(2d)$ to obtain the lemma. \hfill$\square$

\subsection{A common prior}\label{sec:prior}

\begin{proposition}[Common prior]\label{prop:prior}
Let $\cQ$ be a nonempty family of realizable samples and $2\le d<\infty$, allowing $\ell=\infty$. Let $\mu$ be a probability measure on $\cH$. Assume that $[s]=\{h\in\cH:s\subseteq h\}$ is measurable for each $s\in\cQ$, as is $\{h\in\cH:h(x)=1\}$ for every $x\in X$. Suppose $\mu([s])\ge\alpha>0$ for every $s\in\cQ$. Then
\[
 p_{\cQ}\le C d^{d/(d+1)}[\log(2+\log(1/\alpha)/d)]^{3-2/(d+1)} .
\]
\end{proposition}
\begin{proof}
If $\alpha=1$, any two samples are compatible. Otherwise set
\[
 L=\max\{1,\lceil\log(4\log(1/\alpha)/d)\rceil\},\qquad m=\lceil(8 C_3\sqrt d\,L)^{2d/(d+1)}\rceil ,
\]
using the absolute constant of Lemma~\ref{lem:balanced}. Then $m\ge d$ and $L\eps\le1/8$. If $p_{\cQ}\ge m(L+1)$, Lemma~\ref{lem:extend} gives a tree where on every path a set of mass at least $\alpha$ fits the final key. For fixed $h$ each possible mistake mask determines at most one path by sequentially answering with $h$ and flipping the specified answers. For a path $y$, let $E_y$ be the event that $h$ makes at most $T/8$ mistakes on it. This is a finite Boolean combination of coordinate events and contains $[s]$ for some sample extending the final key. Hence
\[
 \alpha 2^T\le\sum_{y\in\{0,1\}^T}\mu(E_y)
 =\int_{\cH}\sum_{y\in\{0,1\}^T}\mathbf{1}_{E_y}(h)\,d\mu(h)\le B(T,T/8).
\] This contradicts $T\ge4\log(1/\alpha)$ and $H_2(1/8)<3/4$. Thus $p_{\cQ}<m(L+1)$, giving the displayed bound by substitution.
\end{proof}
This is a bound for one family. The masses need not have a uniform positive lower bound over all realizable samples, as would be required to apply this argument throughout the removal process.

\section{The squared logarithm}\label{sec:square}

This section proves the following bound and with it Theorem~\ref{thm:main}. The random half-sample, the concave charge and the comparison between deleting a point and increasing its weight are due to \citet[Appendix~E]{huanglu}. We use their argument with a different potential.

\begin{theorem}\label{thm:square}
If $1\le d$ and $\ell<\infty$, then
\[
 p(\cH)\le\min\big\{\ell,\ 4096\,C_4^2\,d\,\ln^2(16\ell/d)+2d\big\},
\]
where $C_4$ is the constant of Lemma~\ref{lem:signs}. The class and the domain can be infinite.
\end{theorem}

\begin{lemma}[Signs]\label{lem:signs}
Let $\varnothing\ne F\subseteq\{0,1\}^k$ have VC dimension at most $d\ge1$, and let $\xi_1,\ldots,\xi_k$ be independent uniform signs. Then $\E\max_{f\in F}\sum_i\xi_if_i\le C_4\sqrt{kd}$ for an absolute $C_4\ge1$.
\end{lemma}
\begin{proof}
Insert a zero column after each column of $F$. This preserves the VC dimension, which is all that the proof of Lemma~\ref{lem:random} uses. With $m=k$ and the consecutive pairing, $Z(f)=\sum_i\xi_if_i$ and $\E\max_f|Z(f)|\le2m\,C_0\sqrt{d/m}$. Take $C_4=2C_0$.
\end{proof}

\subsection{A potential on trees with early stopping}
Write $e_{x,y}(h)=\mathbf 1\{h(x)\ne y\}$. For a bounded real function $L$ on $\cH$ put
\begin{equation}\label{eq:F}
 F(L)=\inf_{\mathcal T}\ \E\Big[\inf_{h\in\cH}\Big(L(h)+\sum_{i=1}^{\tau}e_{x_i,Y_i}(h)\Big)-\frac{3\tau}{8}\Big].
\end{equation}
The infimum is over finite query trees $\mathcal T$ that may stop at any node, including the root. At a node that does not stop, the tree asks a coordinate $x_i$ determined by the previous answers and receives an independent fair bit $Y_i$. The stopping depth is $\tau$. Each tree has finite depth, and there is no common depth bound. Neither the queries nor the answers have to occur in a sample.

\begin{lemma}\label{lem:F}
Let $1\le\ell<\infty$. Then $F$ is finite and concave, $F(0)\ge-512\ell$, and $F(L)\le\inf_hL(h)$. For every $x\in X$ and all bounded $L,V,W$,
\begin{align}
 \tfrac12\big(F(L+e_{x,0})+F(L+e_{x,1})\big)&\ge F(L)+\tfrac38,\label{eq:Fext}\\
 F(L+V)-F(L+W)&\le\sup_{h\in\cH}\big(V(h)-W(h)\big).\label{eq:Fcomp}
\end{align}
\end{lemma}
\begin{proof}
Stopping at the root gives the upper bound. For the lower bound at $L=0$, fix a tree and $n\ge1$. Truncate it at depth $n$ and pad shorter branches arbitrarily to that depth. By Lemma~\ref{lem:path},
\[
 \Pr\Big(\tau=n,\ \min_{h}\sum_{i=1}^{n}e_{x_i,Y_i}(h)\le\frac{3n}{8}\Big)\le2^{-n}B(n,\ell)B(n,3n/8).
\]
For $n\ge1024\ell$, \eqref{eq:hball} bounds the right side by $2^{-n/32}$, since $H_2(1/1024)<0.012$ and $H_2(3/8)<0.955$. The bracket in \eqref{eq:F} is negative only on such events, and then it is at least $-3n/8$. Stops at depth below $1024\ell$ therefore contribute at most $384\ell$ to the expected negative part, and the others at most $\sum_{n\ge1024}(3n/8)2^{-n/32}<1$. This bound is uniform over trees. A bounded $L$ changes every value by at most $\sup_h|L(h)|$, so $F$ is finite.

For \eqref{eq:Fext}, ask $x$ at the root and continue below the answer $y$ with a tree that is nearly optimal for $L+e_{x,y}$. The two subtrees can have different depths. The extra step costs $3/8$. Let the approximation errors tend to zero.

For a fixed tree, choose a hypothesis separately at each leaf. The resulting expectation is affine in $L$, and its linear part is a convex combination of evaluations at hypotheses. Finitely many leaf infima can be approximated simultaneously, so $F$ is the infimum of these affine functions over trees and assignments. Hence $F$ is concave. Each such affine function changes by at most $\sup_h(V(h)-W(h))$ from $L+W$ to $L+V$. Taking infima preserves this one-sided comparison and gives \eqref{eq:Fcomp}.
\end{proof}

\subsection{One random half and a simultaneous increase}
We compare finite increments of both halves at the same random input. This avoids differentiating an infimum over trees and needs no maximizing key.

\medskip
\noindent\textbf{Proof of Theorem~\ref{thm:square}.}
Fix a nonempty family $\cQ$ and set $m=p_{\cQ}$. Section~\ref{sec:elementary} gives $m\le\ell$. Assume $m\ge1$. Put
\[
 \theta=\tfrac18,\qquad T=2^{14}\ell/d,\qquad \Lambda=\ln T,\qquad
 a(w)=\theta w\Big(1-\frac{\ln w}{2\Lambda}\Big)\quad(1\le w\le T).
\]
The charge $a$ is increasing and concave, $a(1)=\theta$, $a(w)\ge\theta w/2$, and
\begin{equation}\label{eq:charge}
 a(w)/w-a'(w)=\frac{\theta}{2\Lambda}.
\end{equation}
For a present key $S$ of size at most $m$, take weights $w_i\in[1,T]$ on its labeled points $i=(x,y)$ and write $e_i=e_{x,y}$. With independent fair bits $\varepsilon_i$ let
\[
 L_\varepsilon=\sum_{i\in S}\varepsilon_iw_ie_i,\qquad J(S,w)=\E F(L_\varepsilon)-\sum_{i\in S}a(w_i).
\]
Some hypothesis fits $S$, so $F(L_\varepsilon)\le0$. The empty key has $J=F(0)\ge-512\ell$. Choose $(S,w)$ within $\delta=\theta/(32\Lambda)$ of the supremum of $J$ over all these keys and weights.

\paragraph{The key is full.}
If $|S|<m$, the key fails, and a conflict gives a coordinate outside its domain at which both labeled extensions are present. Add one of them with unit weight. Conditional on the old bits, the new bit includes the point with probability $1/2$. By \eqref{eq:Fext}, the gain averaged over both labels and the new bit, net of the charge $a(1)$, is at least $3/16-1/8=1/16>\delta$. Averaging over the old bits, one fixed label gains more than $\delta$. This is impossible, so $|S|=m$.

\paragraph{Heavy points.}
Comparison with the empty key and $a(w)\ge\theta w/2$ give $\sum_iw_i\le2(512\ell+\delta)/\theta$. Let $I=\{i:w_i\le T-1\}$ and $k=|I|$. Every other weight exceeds $T/2$, so
\[
 m-k\le\frac{4(512\ell+\delta)}{\theta T}\le2d .
\]

\paragraph{Light points.}
Suppose $k>0$. Put $t=1/k$ and
\[
 V=\sum_{i\in I}(1-\varepsilon_i)e_i,\qquad W=\sum_{i\in I}\varepsilon_ie_i .
\]
Increasing every weight in $I$ by $t$ is feasible and replaces $L_\varepsilon$ by $L_\varepsilon+tW$. The choice of $(S,w)$ and concavity of $a$ give
\begin{equation}\label{eq:up}
 \E\big[F(L_\varepsilon+tW)-F(L_\varepsilon)\big]\le t\sum_{i\in I}a'(w_i)+\delta .
\end{equation}
Deleting any $i\in I$ leaves a present key. The infimum defining $F$ is taken afresh for the new input, and no common query history has to generate the two keys. The first term of $J$ for the smaller key equals that of the old key conditional on $\varepsilon_i=0$. Pairing the two values of this bit gives
\[
 \E\big[(1-\varepsilon_i)\big(F(L_\varepsilon+w_ie_i)-F(L_\varepsilon)\big)\big]\ge a(w_i)-\delta .
\]
For fixed bits, put weight $t(1-\varepsilon_i)/w_i$ on $L_\varepsilon+w_ie_i$ for each $i\in I$. The total is at most $tk=1$. Put the balance on $L_\varepsilon$. The barycenter is $L_\varepsilon+tV$. Concavity of $F$ and the preceding display give
\begin{equation}\label{eq:down}
 \E\big[F(L_\varepsilon+tV)-F(L_\varepsilon)\big]\ge t\sum_{i\in I}\frac{a(w_i)-\delta}{w_i}.
\end{equation}
Subtract \eqref{eq:up} from \eqref{eq:down}, apply \eqref{eq:Fcomp} and \eqref{eq:charge}, and divide by $t$. Since $\sum_{i\in I}1/w_i\le k$ and $1/t=k$,
\[
 \frac{7k\theta}{16\Lambda}=k\Big(\frac{\theta}{2\Lambda}-2\delta\Big)
 \le\E\max_{h\in\cH}\sum_{i\in I}(1-2\varepsilon_i)e_i(h)\le C_4\sqrt{kd}.
\]
The last step is Lemma~\ref{lem:signs} for the error rows on $I$, which have VC dimension at most $d$ because flipping fixed labels preserves shattering. The dimension here is $d$ even though $\ell$ paid for the initial deficit $F(0)$. Thus $k\le(128C_4\Lambda/7)^2d$. Since $2^{14}=16^{7/2}$ we have $\Lambda\le\frac72\ln(16\ell/d)$, so $k\le4096\,C_4^2\,d\ln^2(16\ell/d)$. Adding the heavy points proves the theorem. \hfill$\square$

\medskip
\noindent\textbf{Proof of Theorem~\ref{thm:main}.}
Section~\ref{sec:elementary} handles $d\le1$. For $d\ge2$, Theorem~\ref{thm:square} gives $p(\cH)\le\min\{\ell,Cd\log^2(2+\ell/d)\}$. Combine this with Propositions~\ref{prop:peel} and~\ref{prop:teach}. \hfill$\square$

\subsection{A second proof with experts on histories}\label{sec:experts}
A second proof keeps the log partition function of \citet{huanglu} and changes its domain. We record the construction and the points at which it differs.

Fix one conflict coordinate for every present key of size below $m$. A \emph{history} starts with the empty key. A move either asks the chosen coordinate and appends the answer, when the key has size below $m$, or deletes one point of the key. Let
\[
 W=(16\ell/d)^2,\quad\lambda=\ln W,\quad\eta=\frac{\theta}{4\lambda},\quad M=\lceil100\,\ell\lambda\ln(100\lambda)\rceil ,
\]
and consider the finitely many histories with at most $M$ moves. Index experts by sets $A\subseteq\{1,\ldots,M\}$ of size at most $\ell$, numbering the queries only. An expert keeps a nonempty subclass, initially $\cH$. At a query it predicts the only possible label if there is one. Otherwise it predicts the label whose subclass has larger Littlestone dimension, and the opposite label at indices in $A$. It restricts its subclass to its own prediction and never uses the answers. Both children of a query therefore inherit the same prediction, and a deletion leaves all recorded predictions unchanged. On a history the predictions of an expert agree with one hypothesis. Conversely, replaying all queried coordinates with a hypothesis fitting the current key departs from the larger-dimension label at most $\ell$ times, as in Lemma~\ref{lem:path}. These positions name an expert that fits the key.

With the uniform prior $\pi$ on experts, $\beta=\ln B(M,\ell)$ and $\chi_i(E)$ the error of $E$ at the query that created $i$, maximize
\[
 \E\Big[-\ln\sum_E\pi(E)\exp\Big(-\sum_{i\in S}\varepsilon_iw_i\chi_i(E)\Big)\Big]-\sum_{i\in S}a_\lambda(w_i)-\eta q
\]
over histories with $q\le M$ moves and weights in $[1,W]$, where $a_\lambda$ is the charge above with $\lambda$ in place of $\Lambda$. The fitting expert bounds the first term by $\beta$, and the empty history scores zero. Hence $\sum a_\lambda(w_i)+\eta q\le\beta$, and $\beta/\eta<M$ by the choice of $M$. A maximizing history thus has all its moves available. The fee is the only place where the length of a history enters.

The three comparisons are those of \citet{huanglu}. If $|S|<m$, the two labels multiply the partition sum by factors averaging $(1+e^{-1})/2$, and the gain is at least $\frac12\ln\frac{2}{1+e^{-1}}>\frac12\ln\frac{16}{11}>\frac5{27}$, which exceeds $a_\lambda(1)+\eta\le\frac5{32}$. For a point with $w_i<W$, deletion costs one move and gives
$\frac12(f_i(w_i)-f_i(0))\ge a_\lambda(w_i)-\eta$, while a small increase gives $\frac12f_i'(w_i)\le a_\lambda'(w_i)$. Here $f_i(v)$ is the first term with $\varepsilon_iw_i$ replaced by $v$. Concavity, \eqref{eq:charge} with $\lambda$ in place of $\Lambda$, and $w_i\ge1$ yield $\frac12(f_i'(0)-f_i'(w_i))\ge\theta/(4\lambda)$. The left side is $\E[(1-2\varepsilon_i)\chi_i(E)]$ for an expert drawn from the Gibbs law. Lemma~\ref{lem:signs} bounds the number of such points by $1024\,C_4^2\lambda^2d$. At most $16\beta/W\le2d$ weights equal $W$. This gives the bound of Theorem~\ref{thm:square} again.

A prior on $\cH$ itself cannot replace the experts when $\cH$ is infinite. For the singletons on an infinite domain, the one-point positive samples are consistent with pairwise disjoint sets of hypotheses, so no prior gives all of them mass bounded away from zero.

\section{The cost of a fixed list}\label{sec:example}

\begin{theorem}\label{thm:gap}
There is a class $H$ on six coordinates with
\[
 \VC(H)=\RT(H)=\RT^*(H)=\mathrm{sc}(H)=2,\qquad p(H)=\LD(H)=3 .
\]
For every $k\ge1$, $H^k$ admits a proper stable scheme of size $2k$ and has $\RT^*(H^k)=2k$. The minimum size for encoders taking the first contained key in a fixed order is $p(H^k)=3k$.
\end{theorem}
\begin{proof}
\emph{The class and the list lower bound.} Name the coordinates $a,0,1,2,3,4$, using indices modulo five on the last five. The following lists specify the eleven rows by their first bit and remaining word.
\[
\begin{array}{c|llllll}
 a&\multicolumn{6}{l}{\text{Words on }0,1,2,3,4}\\ \hline
 0&00111&01100&11100&10011&10001\\
 1&00110&01110&11011&11001&00010&11000
\end{array}
\]
Warmuth's class in \citet[Figure~1]{doliwa} uses five cycle edges and the complements of five diagonals. It already has recursive teaching dimension three. Here the cycle serves to specify overlapping sample domains. Both slices support the required patterns, yet every projection admits teaching with two points.

In each slice, every ordered consecutive pair $(i,i+1)$ realizes $00,01,11$. Form a family of thirty samples by specifying $a=b$ and the labels $(u,v)$ on $(i,i+1)$, for both $b$, all five $i$, and each of those three patterns. All these samples are realizable.

Every present key of size two leaves a conflict. A consecutive pair leaves both labels at $a$. A key fixing $a$ and assigning zero to $i$ leaves both labels at $i+1$, and one assigning one to $i$ leaves both labels at $i-1$. Every shorter present key extends to a present pair, so it also leaves a conflict. This proves $p(H)\ge3$. Conversely, $p(H)\le\LD(H)\le\lfloor\log 11\rfloor=3$.

\emph{Projected teaching.} Columns $0,1$ realize all four patterns, and every single-coordinate label occurs at least twice in $H$. Hence $\VC(H),\RT(H)\ge2$. For the upper bounds, first consider all triples. In lexicographic order of the \emph{omitted} triples, with $a$ first in the alphabet, the numbers of distinct projected words are
\[
 7,7,7,7,6,6,6,6,7,6,\quad 7,6,7,5,6,7,7,7,6,7 .
\]
No triple is shattered. On three coordinates a nonempty subfamily with no word isolated by a pair must contain, with each word, all three single-bit flips. It must therefore be the full cube. This proves the teaching bound on triples. For smaller domains use every coordinate.

For the remaining projections the table below gives a deletion certificate. Start with the set $V$ of distinct words on the retained columns $D$. In a round, delete simultaneously all $w\in V$ for which
\[
 \min_{\{i,j\}\subseteq D}
 \sum_{v\in V}\mathbf{1}\{(v_i,v_j)=(w_i,w_j)\}=1 .
\]
The entries in each count column give the successive numbers deleted until $V$ is empty. Each omission listed in one cell gives the same counts separately.
\begin{center}
\small
\begin{tabular}{lc@{\qquad}lc}
\toprule
Omitted & Counts & Omitted & Counts\\ \midrule
$\varnothing,a$ & $5,5,1$ & $4$ & $5,5$\\
$0,a0$ & $3,5,2$ & $a1,a3,13$ & $6,2$\\
$1$ & $5,4,1$ & $01,04,12$ & $3,4,2$\\
$2$ & $4,4,2$ & $02,03,23,34$ & $4,4$\\
$3,a2,a4,14$ & $5,3,1$ & $24$ & $4,5$\\ \bottomrule
\end{tabular}
\end{center}
For example, in the full table the first round removes $000111$, $001100$, $011100$, $010001$, $100010$, as witnessed respectively by the column pairs $04,03,02,13,02$. At the first round meeting any given nonempty subfamily, the isolating pair of a deleted member still isolates it in that subfamily. Hence every projection has recursive teaching dimension at most two.

\emph{A proper two-point scheme.}
For each labeled pair $t$, the table gives a partial word $w_t$ in coordinate order $a01234$, with a dash for an unspecified bit. The row specifies the coordinates of $t$ and the column their labels in the indicated order. For example, the entry in row $a2$ and column $01$ is $000111$, so a sample extending $(a=0,2=1)$ and contained in $000111$ uses that pair.
\begin{center}
\footnotesize
\setlength{\tabcolsep}{3.5pt}
\begin{tabular}{ccccc@{\qquad}ccccc}
\toprule
Pair & 00 & 01 & 10 & 11 & Pair & 00 & 01 & 10 & 11\\ \midrule
$a0$&\texttt{000-1-}&\texttt{0111-0}&\texttt{10----}&\texttt{11----}&$04$&\texttt{10---0}&\texttt{000-11}&\texttt{11---0}&\texttt{11-001}\\
$a1$&\texttt{0-001-}&\texttt{0011-0}&\texttt{1-0---}&\texttt{1-1---}&$12$&\texttt{100010}&\texttt{100110}&\texttt{111000}&\texttt{1-111-}\\
$a2$&\texttt{01-001}&\texttt{000111}&\texttt{1--0--}&\texttt{1--1--}&$13$&\texttt{010001}&\texttt{1-0-10}&\texttt{1-1-00}&\texttt{111011}\\
$a3$&\texttt{011100}&\texttt{01-011}&\texttt{1---0-}&\texttt{1---1-}&$14$&\texttt{1-0--0}&\texttt{0-0011}&\texttt{1-1110}&\texttt{111001}\\
$a4$&\texttt{00-1-0}&\texttt{01--01}&\texttt{1----0}&\texttt{1----1}&$23$&\texttt{1--000}&\texttt{1--010}&\texttt{--1100}&\texttt{1--110}\\
$01$&\texttt{100-10}&\texttt{101-10}&\texttt{010011}&\texttt{111-00}&$24$&\texttt{1--0-0}&\texttt{1--001}&\texttt{1--1-0}&\texttt{-00111}\\
$02$&\texttt{10-010}&\texttt{101110}&\texttt{11-000}&\texttt{-11100}&$34$&\texttt{1---00}&\texttt{1---01}&\texttt{1---10}&\texttt{1--011}\\
$03$&\texttt{001100}&\texttt{10--10}&\texttt{11--00}&\texttt{11-011}&&&&&\\
\bottomrule
\end{tabular}
\end{center}
We found the table by a satisfiability search. The following direct check requires no solver. The intervals $[t,w_t]=\{s:t\subseteq s\subseteq w_t\}$ partition all realizable samples of size at least two. Each $w_t$ contains its pair and is contained in at least one row of $H$. For each $h\in H$ and each subset $D$ of at least two columns, insert $\restr{h}{D}$ once into a set $S$. For each $s\in S$ count pairs $t\subseteq s$ such that all specified bits of $s$ equal the corresponding bits of $w_t$ (a dash there fails the test). Grouping by size gives
\[
\begin{array}{l|rrrrr}
 |s|&2&3&4&5&6\\ \hline
 \text{Distinct samples}&60&130&129&60&11\\
 \text{With exactly one matching pair}&60&130&129&60&11
\end{array}
\]
For reproducibility, the following pseudocode checks both the deletion test and the intervals. Here $P_2(U)$ lists the two-element subsets of $U$ and $\operatorname{tr}(h,D)$ keeps the labeled pairs of $h$ on $D$.
\begin{quote}
\small
\begin{tabbing}
\quad\=\quad\=\quad\=\quad\=\kill
\textbf{for each} $D\subseteq\{a,0,1,2,3,4\}$ with $|D|\ge 2$\\
\> $V\gets\{\operatorname{tr}(h,D):h\in H\}$\\
\> \textbf{for each} $s\in V$ \textbf{assert} $\sum_{t\in P_2(s)}\mathbf{1}\{s\subseteq w_t\}=1$\\
\> \textbf{while} $V\ne\varnothing$\\
\>\> $U\gets\{s\in V:\exists\,t\in P_2(s),\ \sum_{v\in V}\mathbf{1}\{t\subseteq v\}=1\}$\\
\>\> \textbf{assert} $U\ne\varnothing$, record $|U|$, and set $V\gets V\setminus U$
\end{tabbing}
\end{quote}
For the $390$ samples of size at least two, the encoder returns the unique matching pair. For smaller samples return the sample itself. Decode a pair to the first row extending $w_t$ and a smaller message to the first row extending it. This is proper and consistent. Every intermediate sample between $t$ and $s$ lies in the same interval, proving \eqref{eq:stability}.

To exclude size one, project onto columns $2,3,4$. The seven distinct words require seven different messages, exhausting the empty set and all six labeled singletons. Each singleton must encode itself by stability applied to a word using it. But the word using the empty message forces each of its singletons to encode to the empty message, a contradiction.

\emph{Products.} Let $A,B$ be finite classes on disjoint domains, and let $A\times B$ consist of all concatenations. We claim
\[
 p(A\times B)=p(A)+p(B),\qquad
 \RT^*(A\times B)=\RT^*(A)+\RT^*(B).
\]
Given a family of samples, choose a successful key on its first-block projections. Keep only samples containing it and choose a successful key on their second-block projections. Their union is present and ensures compatibility in both blocks. The same argument preserves the common-domain condition. This proves both upper bounds by Proposition~\ref{prop:teach}. For either reverse bound take the product of two families attaining the respective maxima. For any present key the samples containing it form the product of the two corresponding nonempty subfamilies. Compatibility forces both component keys to be successful. Adding their sizes gives the lower bound. For a general stable scheme on a product, encode each block separately and take the union. The coordinates identify the blocks and stability holds block by block. Iterating our proper two-point scheme and the two equalities proves the theorem.
\end{proof}

\section{Domain sizes in the quadratic lower bounds}\label{app:scale}

We take the reported quadratic lower bounds as hypotheses for this comparison. We distinguish the cardinalities of the constructed domains from bounds on the Littlestone dimensions of their classes. For either example with domain size $n$ we have
\[
 d\,2^{\Omega(\sqrt d)}\le\ell\le\log|\cH|.
\]
The first inequality follows from Corollary~\ref{cor:scale} and the reported quadratic teaching lower bound. The second counts realized paths. Neither endpoint is asserted to be the exact dimension.

\paragraph{The finite-field construction.}
In \citet[Sections~3 and~7]{chen}, rename their parameter $n$ as $s=\Theta(d)$ and write $b=s^4$, $r=s^2$. The initial domain has size $u_0=1$. Level $i$ has $b u_{i-1}$ continuation and color pairs. With field size $q_i\ge b u_{i-1}$, the address set has size $3b u_{i-1}q_i$. Appending the old domain gives
\[
 u_i=3b q_i u_{i-1}^2\ \ge\ 3b^2 u_{i-1}^3.
\]
The final padding adds $t\le d$ free coordinates, so $n=u_r+t$. There are at most $u_r2^t$ concepts since an unpadded concept is indexed by one domain point. The lower recurrence alone forces at least double exponential growth. For a concrete instantiation take the smallest power of two at least $bu_{i-1}$ as $q_i$, so $q_i<2bu_{i-1}$. Such a field exists for $q_i=2^j$. In a splitting field of $x^{2^j}-x$ over the two-element field the derivative is $-1$, so there are $2^j$ distinct roots. They form a field since the $2^j$-power map preserves addition, multiplication and inverses of nonzero elements. One obtains a splitting field by repeatedly adjoining roots via quotienting by irreducible factors. Taking logarithms of the recurrence gives
\[
 \tfrac{3^r-1}{2}\log(3b^2)\le\log u_r
 \le\tfrac{3^r-1}{2}\log(6b^2).
\]
Thus $n=2^{2^{\Theta(d^2)}}$ for these choices, and $\ell\le t+\log u_r=2^{O(d^2)}$. In particular, along this sequence
\begin{gather*}
 \log(2+\ell/d)=O(d^2),\qquad p(\cH)\ge\RT(\cH)=\Omega(d^2)\\
 \Longrightarrow\quad p(\cH)/d=\Omega\big(\sqrt{\log(2+\ell/d)}\big).
\end{gather*}
This is a consequence for growing $d$. It does not establish a logarithmic lower bound at fixed dimension or identify $p$ with unrestricted compression.

\paragraph{The iterated function-space construction.}
The announcement of \citet{benevides} states an existence result. We count the types in the accompanying formal construction \citep[commit \texttt{390bdb0}]{lean}. The modules \texttt{Scale} and \texttt{Field} in \texttt{Quadratic/Geometry} use an integer $s=\lfloor\sqrt{d/B}\rfloor$ for a fixed positive budget $B$, depth $k=s^4=\Theta(d^2)$, multiplicity $m=s^{40}$ and field size $q=2^{k^2}$. In \texttt{Core}, the initial type is the field. At each of $k$ steps, \texttt{Stage} defines the lifted type as
\[
 ((X_i\times[m])\to F)\times X_i,\qquad |F|=q,\quad [m]=\{1,\ldots,m\}.
\]
Writing $u_i=|X_i|$ gives $u_0=q$ and $u_{i+1}=u_i q^{m u_i}$. The modules \texttt{Private} and \texttt{Transfer} add $d$ shared coordinates and one private copy of $X_k$ for each subset of the shared coordinates. Consequently
\[
 n=d+2^d u_k,\qquad |\cH|\le 2^d u_k,\qquad \ell\le d+\log u_k .
\]
Already $u_{i+1}\ge 2^{u_i}$ gives a tower of height at least $k$ above the base $q$. These sizes refer to the displayed implementations. The smallest possible domains for quadratic examples are unknown from these calculations.

\section{Limits of the method}\label{sec:limits}

\paragraph{Can the error budgets vary by level?}
Consider a binary schedule with $L$ merges along a root-to-leaf path, initial block size $m_0$ and output sizes $m_1,\ldots,m_L$. Suppose we certify the total error by adding charges $c\sqrt d\,m_j^{-\gamma}$, with fixed $c\ge1$ and $\gamma=1/2$ or $(d+1)/(2d)$. Even granting this estimate for arbitrary output sizes, nonuniform allocation alone cannot lower the exponent in this analysis. Before the last block the first $q=L-1$ positive levels coexist because $2^L-1$ has all $L$ bits set. For $q\ge1$, put $S=\sum_{j=1}^q m_j$. Convexity gives
\[
 1/8\ \ge\ c\sqrt d\sum_{j=1}^q m_j^{-\gamma}
 \ \ge\ c\sqrt d\,q(S/q)^{-\gamma},
 \qquad S\ge(8c\sqrt d)^{1/\gamma}q^{1+1/\gamma}.
\]
Indeed, summing the tangent-line inequalities at $S/q$ cancels the linear terms. Equal sizes minimize the sum for fixed $S$. Even varying $L$ cannot circumvent this for large $R=\ell/d$. Either $m_0\ge d\sqrt R$, already larger asymptotically than $d\log^3(2+R)$, or $m_02^L\ge16\ell$ forces $L\ge\log(16\sqrt R)$. This calculation concerns the additive error certificate. It leaves open different summaries or analyses that exploit cancellation. Section~\ref{sec:square} is such an analysis. It keeps all scales in one weighted key and uses a single sign bound.

\paragraph{Finite samples at VC dimension one.}
For finite samples alone, size one suffices whenever $d=1$, even if $\ell=\infty$. Fix $h_0\in\cH$ and put $D_x=\{h:h(x)\ne h_0(x)\}$. Two intersecting sets $D_x,D_y$ are nested, since otherwise the intersection, both differences and $h_0$ shatter the pair. The disagreements of a realizable sample with $h_0$ thus form a chain of sets. Keep a point $x$ with minimal $D_x$, breaking ties by a fixed order. Predict opposite to $h_0$ exactly at $y$ with $D_x\subseteq D_y$. This covers every observed disagreement and no observed agreement, as a realizing hypothesis belongs to $D_x$. If there is no disagreement, send nothing and predict $h_0$. Deleting unselected points preserves the choice.

For thresholds $\mathbf{1}\{x\ge t\}$ on $\mathbb Q$ with real $t$, one may simply send the largest observed zero $x$ and predict one above $x$, defaulting to all ones. This decoder is allowed to be improper. Yet the family of all finite realizable samples has no finite successful key. Between the largest zero and smallest one of any key, using infinite endpoints if needed, a fresh rational admits both labels. Thus even on finite samples no well-ordered list has finite cost, and the conflict argument gives $\ell=\infty$. If infinite samples are admitted, the uncountably many distinct full rows cannot be recovered from countably many finite messages. Distinct real thresholds give distinct rows by density of the rationals.

\paragraph{Remaining gap.}
For finite classes the comparison in Section~\ref{app:scale} rules out a bound $O(d\log^\eta(2+\ell/d))$ for $p$ with $\eta<1/2$ given the quadratic teaching lower bound. Theorem~\ref{thm:square} gives $\eta=2$. In its proof each light point contributes correlation of order $1/\ln(\ell/d)$ and the sign bound is $\sqrt{kd}$, which forces the square. Is the correct exponent one or two? \citet{huanglu} ask the corresponding question for the domain size. Can $p/\mathrm{sc}$ grow without bound on finite classes of positive VC dimension?

\bibliography{references}

\end{document}